\documentclass[12pt]{article}
\usepackage{amsthm}
\usepackage[margin=1in]{geometry}
\usepackage{graphicx}

\usepackage{graphicx}
\usepackage{tabularx}
\usepackage{multirow}
\usepackage{tablefootnote}
\usepackage{amsmath, amssymb, amsfonts, amsthm, mathrsfs, setspace, fullpage}
\usepackage{enumitem}
\usepackage{bm,booktabs,float,url}
\usepackage{xcolor}

\usepackage[square, authoryear]{natbib}
\usepackage[colorlinks=true, allcolors=black]{hyperref}
\usepackage{hyperref}
\usepackage{amsthm}

\theoremstyle{plain}
\newtheorem{theorem}{Theorem}

\newtheorem{proposition}{Proposition}

\newtheorem{example}{Example}
\newtheorem{assumption}{Assumption}

\theoremstyle{definition}

\theoremstyle{remark}

\newcommand{\E}{\mathbb E}\newcommand{\R}{\mathbb R}
\newcommand{\A}{\mathcal A}\newcommand{\D}{\mathcal D}\newcommand{\Pcal}{\mathcal P}
\newcommand{\X}{\mathcal X}\newcommand{\Y}{\mathcal Y}
\newcommand{\Hcal}{\mathcal H}\newcommand{\Qcal}{\mathcal Q}

\DeclareMathOperator{\KL}{KL}

\DeclareMathOperator{\tr}{tr}
\DeclareMathOperator{\clip}{clip}
\DeclareMathOperator{\softmax}{softmax}

\def\tr{\operatorname{tr}}

\allowdisplaybreaks
\usepackage{graphicx} 
\usepackage{xr}

\title{Understanding Tabular Foundation Models via Operator Learning}

\date{}

\usepackage[T1]{fontenc}
\usepackage{lmodern,microtype}
\hypersetup{
    colorlinks=false,
    pdfborder={0 0 1},
    linkbordercolor={1 0 0}, 
    citebordercolor={0 1 0}, 
    urlbordercolor={0 1 1},  
    pdftitle={Understanding Tabular Foundation Models via Operator Learning},
    pdfsubject={Statistical theory for TabPFN-style pretraining and in-context prediction}
}

\author{
    Yuwen Wang and Junhui Wang \\
    [10pt]
    Department of Statistics and Data Science \\
    Chinese University of Hong Kong 
}

\begin{document}

\maketitle

\onehalfspacing
\begin{abstract}
We develop a unified statistical framework for tabular foundation models from the perspective of operator learning, accommodating heterogeneous regression and classification tasks with varying covariate dimensions, numbers of classes, and sample sizes. TabPFN pretraining is interpreted as learning a regularization of the generally discontinuous operator $\A^*$ that maps the joint distribution of $(X,Y)$ to the conditional density of $Y$ given $X$. We construct a family of Transformers that retain the architecture of TabPFN-v2, induce continuous and statistically stable operators on probability measures, and approximate $\A^*$ under a shared spectral structure across tasks. Convergence rates are established for the conditional Kullback--Leibler risk of the pretrained Transformer, explicitly characterizing its dependence on the number of pretraining tasks, the pretraining context length, and the target sample size. We also establish the joint minimax prediction rate and characterize when pretraining strictly improves the minimax rate over learning from target data alone. Moreover, with sufficient pretraining, a single Transformer can attain the oracle minimax rate simultaneously over a prespecified range of target sample sizes. Finally, we show that the minimum sample size per source task required for rate optimality can first increase and then decrease with the pretraining budget.

\end{abstract}


\newpage
\doublespacing

\section{Introduction}

Tabular foundation models (TFMs) have emerged as a promising paradigm for learning across heterogeneous tabular datasets. A pioneering example is the Tabular Prior-Data Fitted Network (TabPFN; \citealt{hollmann2023tabpfn,hollmann2025}), which builds upon the prior-data fitted network framework of \citet{mueller2022}. Pretrained on a diverse collection of $m$ synthetic tabular datasets $\mathcal D_1,\ldots,\mathcal D_m$, TabPFN predicts the response $Y$ for a new task given a labeled dataset $\mathcal D$ and a query covariate vector $X=x$ without updating its pretrained parameters \citep{hollmann2025}, a mechanism known as in-context learning (ICL; \citealt{brown2020language}). TabPFN has demonstrated superb predictive performance across a wide range of tabular datasets even on small- and medium-sized datasets \citep{hollmann2025,ye2025closer,erickson2025tabarena}. Of particular statistical interest is the finding of \citet{zhang2025tabpfn} that TabPFN can outperform traditional statistical methods in both parametric and nonparametric settings. 

Despite the empirical success of TabPFN, its statistical properties remain relatively unexplored. In closely related work, \citet{nagler2023statistical} analyzes the bias and variance of prior-data fitted network predictors but treats the pretrained network as fixed. The theoretical foundations of ICL have been extensively studied, with particular emphasis on the ability of Transformers to implement
statistical learning algorithms and approximate prediction rules \citep{akyurek2023what,bai2023transformers,li2025universal}, as well as on its generalization properties and statistical convergence rates \citep{li2023algorithms,kim2024transformers,liu2025incontext}.
However, existing analyses of ICL in nonparametric regression and classification typically consider tasks sharing
common input and output spaces and assume the same context length during pretraining and prediction
\citep{kim2024transformers,liu2025incontext}. In contrast, TabPFN is designed to accommodate heterogeneous tabular tasks with varying covariate dimensions, numbers of response classes and context lengths. Moreover, TabPFN predicts the conditional distribution of the
response in both regression and classification \citep{hollmann2025}.

In this paper, we develop a unified statistical framework for TabPFN from the perspective of operator learning,
accommodating heterogeneous tabular tasks in both regression and classification. Within this framework, TabPFN
pretraining is formulated as the problem of learning the conditional-density operator $\A^*:P\mapsto p_P$, which
maps the joint distribution $P$ of $(X,Y)$ to the conditional density $p_P(y\mid x)$ of $Y$ given $X$. Note that
$\A^*$ is generally discontinuous under the Wasserstein topology, a stable regularization of $\A^*$ is necessary.
To this end, we construct a class of Transformers retaining the core architecture of TabPFN-v2 and show that,
under suitable regularity conditions, they induce a family of continuous operators $\{\A_\theta\}$ capable of
approximating $\A^*$ on average across tasks. Although previous studies of ICL have also adopted an operator
perspective, their approximation and recovery guarantees rely on certain continuity of the target mappings \citep{mroueh2023towards, furuya2025universal}, which are thus not suitable for analyzing TabPFN with discontinuous $\A^*$.

To exploit shared structure across tasks with different covariate dimensions, we use knowledge of the pretraining environment $\Pi$
to construct a family of oracle spectral operators that regularize $\A^*$. These operators share a univariate basis obtained by pooling
information across tasks and covariates and can be approximated by the Transformer family $\{\A_\theta\}$. Under regularity conditions,
we derive convergence rates for the conditional Kullback--Leibler (KL) risk of the pretrained Transformer. We establish consistency
without restricting the relative growth of the context lengths during pretraining and prediction, relaxing the common context
length assumption in previous analyses of nonparametric in-context learning \citep{kim2024transformers,liu2025incontext}.

We further characterize the minimax rates of conditional density estimation with and without pretraining. When source and target tasks have comparable sample sizes, pretraining strictly improves the minimax rate if and only if
the number of source tasks diverges and learning the structure shared across tasks is statistically more difficult than
estimating the task-specific components. We determine the number of source tasks required to attain the oracle rate and show that, with sufficient pretraining, a single Transformer can attain this rate simultaneously over a prespecified range of target sample sizes, which 
is the first such result in the literature on Transformer-based nonparametric in-context learning to the best of our knowledge.

Finally, we investigate how the allocation of a fixed pretraining budget across tasks affects the minimax risk. Different combinations of the number of source tasks and the sample size per task can yield different minimax rates. In particular, the minimum sample size per
source task required for rate optimality can first increase and then decrease with the pretraining budget.  Although the allocation of data across tasks has received considerable attention in meta-learning and in-context learning \citep{alshedivat2021data,cioba2022distribute,liu2026unified}, this nonmonotone relationship has, to the best of our knowledge, not previously been established in the literature.

The remainder of the paper is organized as follows. Section~\ref{sec:tfm} introduces TabPFN and its operator representation.
Section~\ref{sec:framework} develops the statistical framework for operator learning and establishes general prediction risk bounds.
Section~\ref{sec:shared-structure} constructs the oracle operator.
Section~\ref{sec:transformer} gives approximation, stability and risk bounds for the Transformer.
Section~\ref{sec:benefits-minimax} studies minimax risk, pretraining allocation and prediction across context lengths.
Technical proofs and additional theoretical results are provided in the appendices.

\section{TabPFN as operator learning}\label{sec:tfm}

The learning procedure of TabPFN-v2 \citep{hollmann2025} consists of a pretraining phase on multiple heterogeneous tabular tasks and a prediction phase on a new task.  Each task is characterized by the joint distribution $P$ of a covariate vector $X$ and a response $Y$, where the covariate dimension $d$ and the number of response classes $c$ may vary between tasks, and thus the underlying joint distributions need not share a common sample space. Let $\iota=d$ for regression and $\iota=(d,c)$ for classification, and let the covariate space $\X_\iota=[0,1]^d$, the response space $\Y_\iota=[0,1]$ for regression and $\Y_\iota=\{1,\ldots,c\}$ for classification. Denote by $\mathcal M_\iota=\Pcal(\X_\iota\times\Y_\iota)$ the space of Borel probability measures on $\X_\iota\times\Y_\iota$. Note that the index $\iota$ is determined by $P$, and thus we suppress it whenever it is clear from the context.

\subsection{Conditional-density operator}

In the first phase, TabPFN generates $m$ synthetic tabular tasks using randomly sampled structural causal models \citep{hollmann2025}. Accordingly, we assume that the distribution of the $m$ pretraining tasks, denoted as $P_1,\ldots,P_m$, are independently drawn from the same distribution $\Pi$ on the task space $\bigcup_{\iota\in\mathcal I}\mathcal M_\iota$, where $\mathcal I$ denotes the set of admissible task indices. 
For each pretraining task $j=1,\ldots,m$, a tabular dataset
$\mathcal D_j=\{(X_{ji},Y_{ji})\}_{i=1}^{a+b}$ is independently
sampled from $P_j$ and partitioned into a support set
$S_j=\{(X_{ji},Y_{ji})\}_{i=1}^a$ and a query set
$Q_j=\{(X_{ji},Y_{ji})\}_{i=a+1}^{a+b}$.
The support and query sizes $a$ and $b$ are fixed across
pretraining tasks for simplicity. Given a support set $S_j$ and a query covariate $x$, a Transformer parameterized by $\theta\in\Theta$
outputs a conditional density $f_\theta(\cdot\mid S_j,x)$. Throughout, conditional densities are defined with respect
to the uniform probability measure $\nu_\iota$ on
$\Y_\iota$, namely Lebesgue measure on $[0,1]$ in regression
or normalized counting measure on $\{1,\ldots,c\}$ in
classification. The network parameters are
estimated by minimizing the negative log-likelihood averaged
over the query observations across all pretraining tasks,
\begin{equation}\label{eq:tabular-training}
L_{m,a,b}(\theta)
=-\frac{1}{mb}\sum_{j=1}^m\sum_{i=a+1}^{a+b}
\log f_\theta(Y_{ji}\mid S_j,X_{ji}).
\end{equation}
We denote the resulting estimator as $\hat\theta$.

Once pretrained, $\hat\theta$ is held fixed for the second prediction phase. Given a new tabular dataset
$\mathcal D_0=\{(X_i,Y_i)\}_{i=1}^n$ independently sampled from the target distribution $P_0$ and a query covariate $x\in\X_{\iota_0}$ with $P_0\sim\Pi$, TabPFN predicts the conditional density $f_{\hat\theta}(\cdot\mid\mathcal D_0,x)$ without updating the network parameters. Various predictive quantities, including conditional means, quantiles and class probabilities,
can be obtained from $f_{\hat\theta}(\cdot\mid\mathcal D_0,x)$.
Notably, the target sample size $n$ need not coincide with
the pretraining support size $a$.

The above learning procedure of TabPFN-v2 can be cast into the framework of operator learning. To see this, consider a task with joint distribution $P\in\mathcal M_\iota$ admitting the decomposition,
\begin{equation}\label{eqn:density_fac}
    P(dx,dy)=w_P(x)p_P(y\mid x)\,dx\,\nu_\iota(dy),
\end{equation}
where $w_P$ is the covariate density and $p_P$ is the conditional density of $Y$ given $X$. Let $\Hcal_\iota=L^2(\X_\iota\times\Y_\iota, dx\,\nu_\iota(dy))$ with its $L_2$ norm $\|\cdot\|_2$, and denote by $\Pcal_{{\rm adm},\iota}$ the collection of distributions in $\mathcal M_\iota$ for which $w_P$ is strictly positive almost everywhere and $p_P\in\Hcal_\iota$. The statistical target is characterized by the conditional-density operator,
\[
\A^*:\bigcup_{\iota\in\mathcal I}\Pcal_{{\rm adm},\iota} \to\bigcup_{\iota\in\mathcal I}\Hcal_\iota,
\]
with $\A^*(P) = p_P$ for each $P \in \bigcup_{\iota\in\mathcal I}\Pcal_{{\rm adm},\iota}$.

\subsection{Regularized operator learning}

Note that the target distribution $P_0$ in the second prediction phase of TabPFN-v2 is unknown, and only a dataset
$\mathcal D_0=\{(X_i,Y_i)\}_{i=1}^n$ randomly sampled from $P_0$ is available. The empirical distribution
$\widehat P_0=n^{-1}\sum_{i=1}^n\delta_{(X_i,Y_i)}$ converges almost surely to $P_0$ under the $1$-Wasserstein
metric $W_{1,\iota_0}$, yet applying the conditional-density
operator $\A^*$ directly to $\widehat P_0$ may yield an inconsistent estimator of $p_{P_0}$, as illustrated in the following Example 1.

\begin{example}\label{exam:discontinuous}
For a task with index $\iota$, consider a sequence of joint
distributions $P_k$ under which $X\sim\mathrm{Unif}([0,1]^d)$
and the conditional density is $p_k(y\mid x)=1+\frac{1}{2}\sin(2\pi kx_1)h_\iota(y)$, where $h_\iota(y)=2y-1$ for regression and $h_\iota(y)=\mathbf{1}\{y=1\}-\mathbf{1}\{y=2\}$ for classification. Let $P_\infty(dx,dy)=dx\,\nu_\iota(dy)$. Then $W_{1,\iota}(P_k,P_\infty)\to0$ as $k\to\infty$, whereas
\[
\|\A^*(P_k)-\A^*(P_\infty)\|_2^2
=\frac{1}{8}\|h_\iota\|_{L^2(\nu_\iota)}^2>0.
\]
\end{example}

Example~\ref{exam:discontinuous} shows that the conditional-density operator $\A^*$ is not continuous with respect to the Wasserstein topology. Even an arbitrarily small perturbation in the joint distribution may result in nonvanishing discrepancies in the corresponding conditional densities. Another difficulty is that the empirical distribution $\widehat P_N$ does not belong to
$\Pcal_{{\rm adm},\iota}$, due to its discrete covariate marginal distribution. Consequently, recovering the conditional
density from the empirical joint distribution constitutes an ill-posed inverse problem, and the Wasserstein-Lipschitz condition in literature \citep{mroueh2023towards} can be a substantial restriction.

The pretraining phase of TabPFN seeks an operator
$\A_{\hat\theta}$ from a family of continuous operators $\{\A_\theta:\theta\in\Theta\}$, each mapping $\mathcal M_\iota$ into $\Hcal_\iota$, that approximate $\A^*$ while remaining stable under perturbations of the input distribution. This can be regarded as a regularization term for the estimation of $\A^*$, which echos the theory of ill-posed inverse problems
\citep{engl1996regularization}. We formally justify this interpretation in Section~\ref{sec:transformer} by showing the TabPFN-v2 predictor $f_\theta$ admits an operator representation,
\[
f_\theta(y\mid\mathcal D_n,x)=[\A_\theta(\widehat P_n)](x,y),
\]
where $\A_\theta$ is a continuous operator from
$\bigcup_{\iota\in\mathcal I}\mathcal M_\iota$ into $\bigcup_{\iota\in\mathcal I}\Hcal_\iota$.  Consequently, the second prediction phase of TabPFN amounts to evaluating the pretrained operator $\A_{\hat\theta}$ at the empirical distribution of the target task, yielding $\widehat p_{P_0}=\A_{\hat\theta}(\widehat P_0)$.

\section{General risk bound for TabPFN}\label{sec:framework}

We first impose some technical conditions on the task distributions $\Pi$. For fixed constants $0<\ell<1<u<\infty$ and
$0<w_-\le1\le w_+<\infty$, let
\[
\D_{\iota} =\left\{q:\X_\iota\times\Y_\iota\to[\ell,u]:
\int_{\Y_\iota}q(x,y)\,\nu_\iota(dy)=1
\text{ for every }x\in\X_\iota\right\}
\]
denote the class of bounded conditional densities, and define the class of regular task distributions by
\[
\Pcal_{{\rm reg},\iota}=\left\{P\in\Pcal_{{\rm adm},\iota}:
p_P\in\D_\iota,\ w_-\le w_P\le w_+\ \text{a.e.}\right\}, 
\]
where $w_P$ is the marginal density defined in \eqref{eqn:density_fac}. Throughout the analysis, we assume that $\Pi$ is supported on $\bigcup_{\iota\in\mathcal I}
\Pcal_{{\rm reg},\iota}$
and that each $\A_\theta$ is a measurable operator mapping
$\mathcal M_\iota$ into $\D_\iota$ for every $\iota$.

Let $P_X$ denote the covariate marginal of $P$, and define
the weighted $L^2$ norm and the conditional Kullback--Leibler
(KL) divergence by
\[
\|f\|_P^2
=\int f^2(x,y)\,P_X(dx)\,\nu_\iota(dy),
\ \mbox{and} \
\KL_P(p,q)
=\int p(x,y)\log\frac{p(x,y)}{q(x,y)}
\,P_X(dx)\,\nu_\iota(dy),
\]
respectively. The ability of the operator family to approximate $\A^*$ at the population level is measured by $\mathcal E_{\rm app}(\Theta;\Pi)=\inf_{\theta\in\Theta}\E_\Pi\KL_P\{\A^*(P),\A_\theta(P)\}$, where $\E_\Pi$ denotes expectation with respect to a task $P$ drawn from $\Pi$. Given the pretraining datasets $\mathcal S=\{\mathcal D_j\}_{j=1}^m$, the predictive performance of the pretrained operator $\A_{\hat\theta}$ on a new task is measured by the expected conditional KL risk,
\begin{equation}\label{eq:general-deployment-risk}
R_{m,a,b,n}^{\rm KL}(\Pi)
=\E_{\mathcal S}\E_\Pi\E_{P_0^n}\KL_{P_0}\{\A^*(P_0),\A_{\hat\theta}(\widehat P_n)\},
\end{equation}
where $\E_{\mathcal S}$, $\E_\Pi$ and $\E_{P_0^n}$ denote expectations with respect to the pretraining datasets $\mathcal S$, the independent target task $P_0\sim\Pi$ and the labeled observations $\mathcal D_0\sim P_0^n$, respectively.

We impose two conditions on the operator family to control
its statistical complexity and sensitivity to sampling
perturbations. Define the uniform pseudometric on $\Theta$ by
\[
d_\infty(\theta,\theta')
=\sup_{\iota\in\mathcal I}
\sup_{R\in\mathcal M_\iota}
\sup_{(x,y)\in\X_\iota\times\Y_\iota}
|[\A_\theta(R)](x,y)-[\A_{\theta'}(R)](x,y)|,
\]
and let $\mathcal N(\delta)$ denote the $\delta$-covering
number of $\Theta$ under $d_\infty$, with centers in $\Theta$.

\begin{assumption}\label{ass:general-regularity}
The operator family is totally bounded under $d_\infty$; that is, $\mathcal N(\delta)<\infty$ for every $\delta>0$.
\end{assumption}

\begin{assumption}\label{ass:operator-regularity}
There exists a deterministic function
$\zeta_\Theta:\mathbb N\to[0,\infty)$ satisfying
$\zeta_\Theta(N)\to0$ as $N\to\infty$ such that for every $N \ge 1$,
\[
\sup_{\theta\in\Theta}
\E_\Pi\E_{P^N}
\|\A_\theta(\widehat P_N)-\A_\theta(P)\|_P^2
\le\zeta_\Theta(N).
\]
\end{assumption}

Assumption~\ref{ass:general-regularity} controls the complexity
of the operator family and holds, for example, when $\Theta$
is compact and $\theta\mapsto\A_\theta$ is continuous in the
uniform norm. Assumption~\ref{ass:operator-regularity} controls
the sampling error incurred by replacing the population
distribution with its empirical counterpart. Such stability
is a central consideration in the regularization of ill-posed
problems \citep{engl1996regularization}. For a fixed operator
family satisfying Assumption~\ref{ass:general-regularity},
continuity of each $\A_\theta$ from
$(\mathcal M_\iota,W_{1,\iota})$ to
$(\Hcal_\iota,\|\cdot\|_2)$ at $\Pi$-almost every task
is sufficient for Assumption~\ref{ass:operator-regularity}.
Both assumptions will be verified for the Transformer
architecture constructed in Section~\ref{sec:transformer}.

We are now ready to establish a general risk bound for the
pretrained operator. Let
$\Gamma(m)=m^{-1}\{\log[2\mathcal N(m^{-1})]+1\}$
denote the complexity term associated with learning from
$m$ independent pretraining tasks.

\begin{theorem}\label{thm:general-convergence}
Suppose Assumptions~\ref{ass:general-regularity}
and~\ref{ass:operator-regularity} hold. Let $\hat\theta\in\Theta$ be an approximate minimizer of the pretraining loss in \eqref{eq:tabular-training}, satisfying $L_{m,a,b}(\hat\theta)\le\inf_{\theta\in\Theta} L_{m,a,b}(\theta)+\varepsilon_{\rm opt}$, where $\varepsilon_{\rm opt}\ge0$ denotes the optimization
error. Then, for every $m,a,b,n\ge1$,
\begin{equation}\label{eq:general-deployment-bound}
R_{m,a,b,n}^{\rm KL}(\Pi)
\le C\left\{
\mathcal E_{\rm app}(\Theta;\Pi)+\Gamma(m)+\zeta_\Theta(a)
+\zeta_\Theta(n)+\E_{\mathcal S}\varepsilon_{\rm opt}\right\},
\end{equation}
where $C$ depends only on $\ell$ and $u$.
\end{theorem}

Theorem~\ref{thm:general-convergence} decomposes the prediction risk bound into the operator approximation error, the estimation error across pretraining tasks, the sampling errors within the pretraining and target tasks, and the optimization error. In particular, $\Gamma(m)$ quantifies the statistical cost of
learning a common operator from finitely many tasks, while $\zeta_\Theta(a)$ and $\zeta_\Theta(n)$ characterize its
sensitivity to sampling perturbations during pretraining and prediction, respectively. The bound accommodates different context lengths during pretraining and prediction and holds uniformly over the query size $b\ge1$.

For a fixed operator family, increasing the target sample size alone does not eliminate the approximation and pretraining errors in the bound. Achieving consistency thus calls for balancing approximation accuracy, statistical complexity and sampling stability. A central question is what structure of the task distribution $\Pi$ allows a common operator to approximate $\A^*$ accurately across heterogeneous tasks.
We address this question in the next section by studying the approximation of joint densities in a shared function space.

\section{Oracle operator for heterogeneous tabular tasks}\label{sec:shared-structure}

The TabPFN predictor $f_{\theta}(y\mid \mathcal{D}, x)$ in \eqref{eq:tabular-training} applies a single pretrained model across heterogeneous tabular datasets. In this section, we construct a continuous oracle operator that regularizes $\A^*$ across admissible task types under an idealized setting where $\Pi$ is explicitly known. This operator serves as an intermediate target for bounding the approximation error $\mathcal E_{\rm app}(\Theta;\Pi)$ in Theorem~\ref{thm:general-convergence}. Throughout the remainder of the paper, regression and classification are treated separately, with fixed upper bounds $1\le d\le d_{\max}$ and $2\le c\le C_{\max}$.

For $P\in\Pcal_{{\rm reg},\iota}$, we approximate the joint density
$g_P(x,y)=w_P(x)p_P(y\mid x)$ in the tensor-product space
$V^{\otimes d}\otimes L^2(\Y_\iota,\nu_\iota)$, where
$V\subset L^2([0,1])$ is a univariate subspace shared across
tasks and covariate coordinates.

For $K\ge1$, we select $V$ subject to $1\in V$ and $\dim V\le K+1$ by minimizing
the expected sum of coordinatewise projection errors $ \mathcal J_\Pi(V) =\E_\Pi\sum_{r=1}^d
\|g_P-\mathsf T_{V,r}g_P\|_2^2$, where $\mathsf T_{V,r}$ applies the orthogonal projection $\mathsf P_V:L^2([0,1])\to V$ to $g_P(x,y)$ viewed as a function of $x_r$ with $(x_{-r},y)$ held fixed. This criterion is analogous to that used in the truncated higher-order singular value decomposition \citep{vannieuwenhoven2012new}.  Write $h_{P,r}(x_r)=g_P(x_r, x_{-r},y)-\int_0^1g_P(t, x_{-r},y)\,dt$ and define the shared covariance operator by
\begin{equation}\label{eq:shared-slice-covariance}
 \mathcal C_\Pi^{\rm sh}=\E_\Pi\sum_{r=1}^d\int h_{P,r}\otimes h_{P,r}\,dx_{-r}\,\nu_\iota(dy),
\end{equation}
where  $(f\otimes f)v=\langle f,v\rangle f$. Then we have $\mathcal J_\Pi(V)=\tr\{(I-\mathsf P_V)\mathcal C_\Pi^{\rm sh}\}$. Let $\lambda_1\ge\lambda_2\ge\cdots$ be the nonnegative eigenvalues of $\mathcal C_\Pi^{\rm sh}$, and $(\phi_k)_{k=1}^\infty$ the corresponding orthonormal eigenfunctions. Set $\lambda_k=0$ beyond the rank,
$\phi_0=1$ and $k_\Pi=\min\{K,\operatorname{rank}(\mathcal C_\Pi^{\rm sh})\}$.
Since $\mathcal C_\Pi^{\rm sh}1=0$, Ky Fan's maximum principle \citep{fan1949theorem} yields
\begin{equation}\label{eq:main-spectral-tail}
 V_K^*=\operatorname{span}\{\phi_0,\ldots,\phi_{k_\Pi}\},
 \qquad
 \mathcal J_\Pi(V_K^*)
 =\min_{1\in V,\ \dim V\le K+1}
 \mathcal J_\Pi(V)
 =\sum_{k>K}\lambda_k.
\end{equation}

Once the shared subspace $V_K^*$ is determined, we can construct a prediction operator that accommodates
arbitrary probability measures, including empirical distributions. To see this, let $g_{P,V}$ denote the
orthogonal projection of $g_P$ onto $V^{\otimes d}\otimes L^2(\Y_\iota,\nu_\iota)$ and write
$\Phi_s(x)=\prod_{r=1}^d\phi_{s_r}(x_r)$ for
$s=(s_1,\ldots,s_d)\in\{0,\ldots,k_\Pi\}^d$. Since $\{\Phi_s\}_s$ forms an orthonormal basis of
$(V_K^*)^{\otimes d}$, we have $g_{P,V_K^*}(x,y)=\sum_s\Phi_s(x)\int_{\X_\iota}\Phi_s(u)g_P(u,y)\,du$. Consequently, for any continuous function $\psi$ on
$\Y_\iota$, Fubini's theorem gives
\begin{equation}\label{eq:coefficient-moment}
 \int_{\Y_\iota}g_{P,V_K^*}(x,y)\psi(y)\,\nu_\iota(dy)
 =\sum_s\Phi_s(x)\E_P\{\Phi_s(X)\psi(Y)\}.
\end{equation} 
The right-hand side depends on $P$ only through moments that
are well defined for arbitrary probability measures whenever
the $\phi_k$ are bounded and continuous. To ensure continuity
of the operator, we partition $\Y$ into $L$ sets
$I_l$, $l=1,\ldots,L$, and introduce continuous functions
$b_l$ on $\Y$ satisfying $\sum_{l=1}^L b_l=1$ and
$\int b_l\,d\nu=1/L$, with $L=c$ in classification.
Details of the construction are given in
Appendix~A.2.
Motivated by \eqref{eq:coefficient-moment}, we define the
oracle operator $\Qcal_{K,L}$ for any $R\in\mathcal M$ by
\begin{equation}\label{eq:common-operator}
 t_l(R,x)=L\sum_s\Phi_s(x)\E_R\{\Phi_s(X)b_l(Y)\}, \ \ [\Qcal_{K,L}(R)](x,y)
 =\frac{L\clip\{t_l(R,x)\}} {\sum_{q=1}^L\clip\{t_q(R,x)\}}, \ y\in I_l,
\end{equation}
where $\clip$ denotes clipping to a positive interval specified in Appendix~A.2.
The operator maps $(\mathcal M,W_1)$ into $\Hcal$ and depends on $R$ only through finitely many
moments of bounded continuous functions, which reduce to sample averages at $\widehat P_N$.

\begin{assumption}\label{ass:spectrum}
For some choice of orthonormal eigenfunctions $(\phi_k)$ and constants $\beta>0$, $0<\alpha\le1$, $\kappa\ge0$ and $C<\infty$,
\begin{equation}\label{eq:spectrum}
 \sum_{k>K}\lambda_k\le CK^{-2\beta}\quad(K\ge1),
 \qquad
 \|\phi_k\|_{C^{0,\alpha}([0,1])}\le Ck^\kappa
 \quad(\lambda_k>0).
\end{equation}
where $\|\cdot\|_{C^{0,\alpha}([0,1])}$ denotes the $\alpha$-H\"older norm on $[0,1]$.
In regression, for some $0<\gamma\le1$, $|p_P(y\mid x)-p_P(y'\mid x)|\le C|y-y'|^\gamma$
for all $y,y'\in[0,1]$, almost every $x$ and $\Pi$-almost
every task.
\end{assumption}
Assumption~\ref{ass:spectrum} controls the decay of the shared spectrum and the smoothness of the corresponding eigenfunctions and conditional density. Denote by $M_{K,L}=\E_\Pi[L(1+k_\Pi)^d]$ the expected number of moments in \eqref{eq:common-operator}. The next proposition establishes approximation and risk bounds for the oracle operator $\Qcal_{K,L}$. 

\begin{proposition}\label{prop:oracle-bounds}
Suppose Assumption~\ref{ass:spectrum} holds. Then $\Qcal_{K,L}$ maps $(\mathcal M_\iota,W_{1,\iota})$ continuously into $\Hcal_\iota$ for every $\iota$, and the approximation error in Theorem~\ref{thm:general-convergence} satisfies
\begin{equation}\label{eq:spectral-app-bound}
 \mathcal E_{\rm app}(\Theta;\Pi)
 \le C\left\{
 \sum_{k>K}\lambda_k+L^{-2\gamma}+
 \inf_{\theta\in\Theta}\E_\Pi
 \|\A_\theta(P)-\Qcal_{K,L}(P)\|_P^2
 \right\}.
\end{equation}
Moreover, for every $N\ge1$,
\begin{equation}\label{eq:ideal-finite-context}
 \E_\Pi\E_{P^N}
 \KL_P\{\A^*(P),\Qcal_{K,L}(\widehat P_N)\}
 \le C\left\{K^{-2\beta}+L^{-2\gamma}+\frac{M_{K,L}}{N}\right\}.
\end{equation}
The term $L^{-2\gamma}$ can be omitted from both bounds in the case of classification.
\end{proposition}

\section{TabPFN Realization and Statistical Guarantees}\label{sec:transformer}

In this section, we formally construct a conditional-density operator
$\A_\theta$ using a Transformer based on the architecture of TabPFN-v2. We
first describe the architecture and show that the resulting operator family
can approximate the oracle operator $\Qcal_{K,L}$ in \eqref{eq:common-operator}.
We then establish finite-sample risk bounds and convergence rates for the
pretrained operator $\A_{\hat\theta}$ obtained by approximately minimizing
the negative log-likelihood in \eqref{eq:tabular-training} without knowledge of the shared
subspace $V_K^*$.

\subsection{Transformer architecture}\label{subsec:tabpfn-architecture}

We consider a Transformer architecture that retains the core
design of TabPFN-v2 \citep{hollmann2025}. Given a labeled dataset
$\mathcal D_N=\{(X_i,Y_i)\}_{i=1}^N$ and a query covariate
$x\in[0,1]^d$, the input is arranged as
\[
 \begin{pmatrix}
 X_{11} & \cdots & X_{1d} & Y_1\\
 \vdots &        & \vdots & \vdots\\
 X_{N1} & \cdots & X_{Nd} & Y_N\\
 x_1    & \cdots & x_d    & 0
 \end{pmatrix}
 \in\R^{(N+1)\times(d+1)},
\]
where the last row corresponds to the query observation with
its response masked. In classification, each response label
$Y_i$ is rescaled to $Y_i/C_{\max}$ before encoding.
Each entry, together with its positional information, is mapped by a shared affine encoder to a $w$-dimensional token, yielding $H^{(0)}\in\mathbb R^{(N+1)\times(d+1)\times w}$, where $w$ is the
token dimension. The precise encoding scheme is given in Appendix~B.3.

The network consists of $T$ Transformer blocks with successive updates
\[
 H^{(t+1)}=\bigl(\mathrm{FF}_t\circ\mathrm{Attn}^{\rm sample}_t
        \circ\mathrm{Attn}^{\rm feature}_t\bigr)(H^{(t)}),
 \qquad t=0,\ldots,T-1.
\]
Each block consists of two multihead softmax attention sublayers and a feedforward sublayer with ReLU activations, each followed by residual addition and layer normalization.  Specifically, feature attention $\mathrm{Attn}^{\rm feature}_t$ is applied along the column dimension to capture relationships among variables, whereas sample attention $\mathrm{Attn}^{\rm sample}_t$ is applied along the row dimension to aggregate information across observations.

Let $h=H^{(T)}_{N+1,d+1}\in\R^w$ denote the final representation of the masked
response token in the query row. To construct the predicted conditional
density, we use the response partition $\{I_l\}_{l=1}^{L}$ in
\eqref{eq:common-operator}, consisting of $L$ equal-length intervals in
regression and $L=c$ singletons in classification. Set $L_{\max}=L$ in
regression and $L_{\max}=C_{\max}$ in classification. Given trainable
parameters $W_{\rm out}\in\R^{L_{\max}\times w}$ and
$b_{\rm out}\in\R^{L_{\max}}$, the predicted cell probabilities are
$\pi_\theta(h)=\softmax\bigl([\clip(W_{\rm out}h+b_{\rm out})]_{1:L}\bigr)$,
where $\clip(\cdot)$ clips each coordinate to a fixed bounded interval and
$[\cdot]_{1:L}$ retains the first $L$ entries. Given the empirical distribution $\widehat P_N=N^{-1}\sum_{i=1}^N\delta_{(X_i,Y_i)}$
and query $x$, the predicted conditional density is
\begin{equation}\label{eq:shared-output-head}
 [\A_\theta(\widehat P_N)](x,y)
 =\mathsf{Head}(h)(y)
 =L\sum_{l=1}^{L}[\pi_\theta(h)]_l\mathbf{1}_{I_l}(y).
\end{equation}
Clipping the logits to a fixed bounded interval keeps this density within common bounds $0<\ell_{\rm out}\le\ell<1<u\le u_{\rm out}<\infty$, so Theorem~\ref{thm:general-convergence} applies.

The sample-attention mechanism naturally extends the Transformer
prediction from empirical distributions to arbitrary probability
measures $R\in\mathcal M$. Specifically, replacing empirical averages
in each sample-attention layer with integration against $R$ and
applying this construction recursively across the $T$ Transformer
blocks yields the final representation $h_\theta^T(R,x)$ of the
query response token and defines
\begin{equation}\label{eq:transformer-summary}
[\A_\theta(R)](x,y)=\mathsf{Head}\{h_\theta^T(R,x)\}(y).
\end{equation}
When $R=\widehat{P}_N$, the integrals reduce to empirical averages, and $\A_\theta(\widehat{P}_N)$ recovers the finite-table Transformer prediction.

The full architectural specification is given in Appendix~B.3. Specifically, the network configuration comprises the depth $T$, token width $w$,
feedforward hidden width $f$, output width $L_{\max}$, and parameter bound
$B$. Its trainable parameters lie in the compact box $\Theta=[-B,B]^{p}$, where $p$ denotes the total number of trainable parameters.

The oracle operator $\Qcal_{K,L}$ in \eqref{eq:common-operator} admits a natural Transformer implementation. 
Feature attention and feedforward layers can approximate the products $\Phi_s(X_i)b_l(Y_i)$ using the same univariate
basis across tasks and covariates. Sample attention with equal scores then computes their empirical averages. Subsequent layers combine these averages with the query features $\Phi_s(x)$ to approximate the oracle density
through the output head. The detailed construction is given in Appendix~B.4.

\subsection{Approximation, stability and convergence rates}\label{sec:statistical-guarantees}

We first establish the approximation, stability and complexity properties of the Transformer operator family constructed above. For each $K\ge1$, let $\Theta_K=[-B_K,B_K]^{p_K}$ denote
the parameter space specified in Appendix~B.4. We take
$L\asymp K^{\beta/\gamma}$ in regression and $L=c$ in classification, and abbreviate $M_{K,L}$ as $M_K$ for the expected number of moments in \eqref{eq:common-operator}.

\begin{proposition}\label{prop:transformer-properties}
For each $K\ge1$, the Transformer operator family $\{\A_\theta:\theta\in\Theta_K\}$ satisfies the following
properties.

\begin{enumerate}[label=(\roman*)]
\item \emph{(Approximation)}
Under Assumption~\ref{ass:spectrum}, there exists a single
$\theta_{\Pi,K}^*\in\Theta_K$ such that
$\E_\Pi\|\A_{\theta_{\Pi,K}^*}(P)-\Qcal_{K,L}(P)\|_P^2
\le CK^{-2\beta}$.
Moreover, for every $N\ge1$,
\begin{equation}\label{eq:transformer-finite-context}
 \E_\Pi\E_{P^N}
 \KL_P\{\A^*(P),\A_{\theta_{\Pi,K}^*}(\widehat P_N)\}
 \le C\left\{K^{-2\beta}+\frac{M_K}{N}\right\}.
\end{equation}

\item \emph{(Stability)}
For every $\theta\in\Theta_K$ and $\iota\in\mathcal I$, $\A_\theta$ maps $(\mathcal M_\iota,W_{1,\iota})$
continuously into $\Hcal_\iota$. Moreover, let $\widehat P_j$ denote the empirical
distribution of the first $j$ observations in a sequence of independent draws from $P$. Then
\begin{equation}\label{eq:main-nested-stability}
 \sup_{\theta\in\Theta_K} \sup_{\iota\in\mathcal I,\,P\in\Pcal_{{\rm reg},\iota}}
 \E\|\A_\theta(\widehat P_a)-\A_\theta(\widehat P_n)\|_P^2
 \le C_K |a^{-1}-n^{-1}|.
\end{equation}

\item \emph{(Complexity)}
For every $\delta>0$, $\log\mathcal N(\delta,\Theta_K,d_\infty) \le p_K\log(1+C_K/\delta)$, where $p_K$ is the number of trainable parameters.
\end{enumerate}
Here the constant $C$ depends only on the common regularity and dimension
bounds, and $C_K$ additionally depends on the network configuration associated with $\Theta_K$.
\end{proposition}

Proposition~\ref{prop:transformer-properties}(i) quantifies the approximation
accuracy of the Transformer family $\{\A_\theta:\theta\in\Theta_K\}$,
controlling the last term in \eqref{eq:spectral-app-bound} and yielding
$\mathcal E_{\rm app}(\Theta_K;\Pi)\le CK^{-2\beta}$. Moreover, the same Transformer parameter attains the oracle risk bound in \eqref{eq:ideal-finite-context} for every $N>0$. The stability and complexity bounds in parts~(ii) and~(iii) verify Assumptions~\ref{ass:operator-regularity} and~\ref{ass:general-regularity}, respectively, with
\[
 \zeta_{\Theta_K}(N)=\frac{C_K}{N},  \ \ \ \ \Gamma(m)\le \frac{p_K\log(1+C_Km)+2}{m}.
\]
The proof is given in Appendix~A.3. To derive explicit convergence rates, we introduce the network complexity and stability exponents $q_{\rm net}$ and $s_{\rm net}$ specified in
Appendix~B.4, which depend only on $d_{\max}$, the regularity exponents in
Assumption~\ref{ass:spectrum} and the network architecture, satisfying
$p_K\lesssim K^{q_{\rm net}}$ and $C_K\lesssim K^{s_{\rm net}}$. Moreover, the expected number of task-specific moments satisfies $M_K\lesssim K^v$ (Lemma~B.3), where
\begin{equation}\label{eq:minimax-target-exponent}
 v=d_{\max}\mathbf1_{\{\kappa\ge\alpha\}}+
 \begin{cases}
 0,&\text{classification},\\
 \beta/\gamma,&\text{regression},
 \end{cases}
 \qquad
 \rho=\frac{2\beta}{2\beta+v}.
\end{equation}
Balancing $K^{-2\beta}$ and $K^v/N$ in \eqref{eq:ideal-finite-context} yields the rate $N^{-\rho}$, which we show to be oracle minimax optimal in Section~\ref{sec:benefits-minimax}.

\begin{theorem}\label{thm:transformer-guarantees}
Suppose Assumption~\ref{ass:spectrum} holds. Let $\hat\theta$
be a measurable approximate minimizer of
\eqref{eq:tabular-training} over $\Theta_K$ as in
Theorem~\ref{thm:general-convergence}. Then, for all
$K,m,a,b,n\ge1$,
\begin{equation}\label{eq:transformer-risk-bounds}
 R_{m,a,b,n}^{\rm KL}(\Pi)
 \le C\left\{
 K^{-2\beta}
 +\frac{K^{q_{\rm net}}\log(CKm)}{m}
 +\frac{M_K}{a}
 +C_K|a^{-1}-n^{-1}|
 +\E_{\mathcal S}\varepsilon_{\rm opt}
 \right\},
\end{equation}
where $C$ depends only on the common regularity and dimension
bounds and the fixed network specifications.
Furthermore, choosing
\[
 K\asymp\min\left\{
 \left(\frac{m}{\log(2m)}\right)^{\frac{1}{2\beta+q_{\rm net}}},
 \ a^{\frac{1}{2\beta+v}},
 \ |a^{-1}-n^{-1}|^{-\frac{1}{2\beta+s_{\rm net}}}
 \right\},
\]
with the last term omitted when $a=n$, yields
\begin{equation}\label{eq:average-optimized}
 R_{m,a,b,n}^{\rm KL}(\Pi)
 \lesssim
 \left(\frac{\log(2m)}{m}\right)^{\frac{2\beta}{2\beta+q_{\rm net}}}
 +a^{-\rho}
 +|a^{-1}-n^{-1}|^{\frac{2\beta}{2\beta+s_{\rm net}}}
 +\E_{\mathcal S}\varepsilon_{\rm opt}.
\end{equation}
\end{theorem}

Theorem~\ref{thm:transformer-guarantees} establishes finite-sample risk bounds
and explicit convergence rates for the pretrained Transformer. The first two
terms in \eqref{eq:transformer-risk-bounds} account for operator approximation
and estimation across pretraining tasks, respectively. The term
$C_K|a^{-1}-n^{-1}|$ captures the cost of transferring the risk bound from
pretraining length $a$ to prediction length $n$. When $a=n$,
\eqref{eq:transformer-risk-bounds} recovers the oracle bound in
\eqref{eq:ideal-finite-context} up to the pretraining estimation and
optimization errors. More generally, \eqref{eq:average-optimized} establishes consistency as $m,a,n\to\infty$ and
$\E_{\mathcal S}\varepsilon_{\rm opt}\to0$, without restrictions on $b\ge1$ or on the relative growth of
$a$ and $n$. This relaxes the assumption of a common context length during pretraining and prediction in previous analyses of nonparametric in-context learning \citep{kim2024transformers,liu2025incontext}.

\section{Minimax optimality and the benefits of pretraining}\label{sec:benefits-minimax}

In this section, we quantify the statistical benefits of pretraining by comparing the minimax rates of conditional density estimation with and without pretraining data. We then show that a single pretrained Transformer can attain the oracle rate simultaneously across a range of target sample sizes. Finally, we investigate how the allocation of a fixed pretraining budget across source tasks affects the minimax risk.

\subsection{Minimax optimality of pretrained Transformers}
\label{sec:minimax-benefit}\label{sec:across-lengths}

Let $\mathcal E$ be the class of task distributions $\Pi$ satisfying
the density bounds of Section~\ref{sec:framework} and
Assumption~\ref{ass:spectrum}, with fixed exponents and sufficiently
large fixed regularity constants. Each of the $m$ source tasks
supplies $h\ge1$ observations, with $h=a+b$ in
Section~\ref{sec:tfm}. Define the minimax risk
\begin{equation}\label{eq:minimax-risks}
 \mathfrak B_{m,h,n}
 =\inf_{\widehat q}\sup_{\Pi\in\mathcal E}
   \E_{\mathcal S}\E_\Pi\E_{P_0^n}
   \KL_{P_0}(p_{P_0},\widehat q),
\end{equation}
where $\widehat q$ ranges over all measurable conditional density estimators based on $(\mathcal S,\mathcal D_0)$. Setting $m=0$ gives the target-only risk $\mathfrak B_{0,h,n}$. We define the oracle minimax risk analogously by allowing $\widehat q$ to depend on $(\Pi,\mathcal D_0)$.

\begin{theorem}\label{thm:comparable}
Suppose $d_{\max}\ge2$ or $\kappa<\alpha$.
If $h\asymp n$, then uniformly over $m\ge0$,
\begin{equation}\label{eq:optimal-allocation}
 \mathfrak B_{m,h,n}  \asymp n^{-\rho}+(n+mh)^{-\eta}\log^\delta\{e(n+mh)\},
\end{equation}
where $\rho$ is defined in \eqref{eq:minimax-target-exponent}, $\eta=2\beta/(2\beta+1+\kappa/\alpha)$ if
$\kappa\ge\alpha$ and $\beta<\alpha+\kappa$, and
$\eta=2\alpha/(2\alpha+1)$ otherwise.
Here $\delta=\mathbf1\{\kappa\ge\alpha,\ \beta=\alpha+\kappa\}$.
\end{theorem}

Theorem~\ref{thm:comparable} establishes explicit minimax rates for conditional density estimation with and without pretraining. The first term $n^{-\rho}$ in \eqref{eq:optimal-allocation}
captures the intrinsic difficulty of estimating the target conditional density from $n$ observations.
By \eqref{eq:ideal-finite-context} and Lemma~B.7, this is precisely the
oracle minimax rate when $\Pi$ is known. 

The benefit of pretraining is characterized by the risk ratio $\mathfrak B_{m,h,n}/\mathfrak B_{0,h,n}$. This ratio tends to zero under the conditions of Theorem~\ref{thm:comparable} if and only if $m\to\infty$ and either $\eta<\rho$ or $\eta=\rho$ with $\delta=1$.
These conditions have a natural interpretation. Pretraining
improves the minimax rate precisely when learning the shared
basis is the dominant source of error for the target sample
alone and sufficiently many source tasks are available.
In either case, the oracle rate $n^{-\rho}$ is attained
if and only if $m\gtrsim n^{\rho/\eta-1}\log^{\delta/\eta}(en)$.

\begin{theorem}\label{thm:pretrained-transformer-minimax}
Fix $a,b\ge1$ and an integer $n_{\max}\ge2$ before pretraining. Suppose that $K=\left\lceil n_{\max}^{1/(2\beta+v)}\right\rceil$ and that pretraining involves sufficiently many tasks, with
$m/\log(2m)\ge C_0 n_{\max}^{(2\beta+q_{\rm net})/(2\beta+v)}$
for some sufficiently large constant $C_0>0$. Then there exists an approximate minimizer $\hat\theta$ with $\varepsilon_{\rm opt}\le C_1(a\wedge n_{\max})^{-\rho}$ such that uniformly over $1\le n\le n_{\max}$,
\begin{equation}\label{eq:simultaneous-lengths}
 \sup_{\Pi\in\mathcal E} R_{m,a,b,n}^{\rm KL}(\Pi)
 \asymp \mathfrak B_{m,a+b,n}
 \asymp n^{-\rho}.
\end{equation}
Moreover, when $n=a\le n_{\max}$, the conclusion holds for every approximate minimizer with
$\sup_{\Pi\in\mathcal E}\E_{\mathcal S}\varepsilon_{\rm opt} \lesssim n^{-\rho}$.
\end{theorem}

Theorem~\ref{thm:pretrained-transformer-minimax} establishes the minimax optimality of a single pretrained Transformer across target sample sizes, providing theoretical support
for the use of TabPFN-v2 on datasets of varying sizes \citep{hollmann2025}. While \citet{kim2024transformers}
assume a common context length during pretraining and prediction, our result shows that the oracle rate can be
attained simultaneously for all $1\le n\le n_{\max}$ without prior knowledge of $n$. When $n=a\le n_{\max}$, the population pretraining loss coincides with the prediction risk up to an additive constant independent
of $\theta$, ensuring the oracle rate for every sufficiently accurate approximate minimizer. A similar result has been derived in nonparametric regression \citep{ching2026efficient}.

\subsection{Optimal allocation of pretraining observations}\label{sec:allocation}

Allocating a fixed pretraining budget of $mh$ observations between the number of tasks $m$ and the sample size $h$ per task involves a trade-off that has received considerable attention in meta-learning \citep{alshedivat2021data,cioba2022distribute}. Theorem~\ref{thm:comparable} establishes the minimax rate for $m$ source tasks of common size $h\asymp n$, which is shown to be optimal over all prespecified allocations of at most $mh$ source observations in Appendix~A.8, even when both the number of tasks
and their sample sizes are allowed to vary. An allocation attaining this rate is called rate optimal. Since $h\asymp n$ suffices for rate optimality, we investigate
how far the sample size per source task can be reduced without
sacrificing the optimal rate.

\begin{theorem}\label{thm:allocation}
Suppose $\eta<\rho$, $mh/n\to\infty$, $n\to\infty$, $h\le n$ and
$\kappa\ne\alpha$. If $\kappa>\alpha$, assume further that
$d_{\max}\ge2$ and $\beta<\alpha+\kappa$.
An allocation of $m$ source tasks of common size $h$ attains
the optimal rate $n^{-\rho}+(mh)^{-\eta}$ if
\begin{equation}\label{eq:allocation-criterion}
 h-1\gtrsim
 \begin{cases}
 \displaystyle
 \min\left\{(mh/n)^{2\alpha/\rho-1},
 \frac{n^{2-\alpha v/\beta}}{mh}\right\},
 & \kappa<\alpha,\\[6pt]
 \displaystyle
 \min\left\{(mh)^{\eta/\rho},
 \frac{n^{1+\rho/\eta}}{mh}\right\},
 & \kappa>\alpha.
 \end{cases}
\end{equation}
This condition is also necessary in classification.
In regression, it is necessary whenever $\kappa<\alpha$ or
$mh\gtrsim n^{\rho/\eta+1/(2\beta+v)}$.
\end{theorem}

Theorem~\ref{thm:allocation} provides conditions on the sample size $h$ per source task for attaining the optimal rate $n^{-\rho}+(mh)^{-\eta}$ under a fixed pretraining budget $mh$. Here $n^{-\rho}$ is the target-task estimation error and $(mh)^{-\eta}$ is the pretraining estimation error. These two terms balance at $mh=n^{\rho/\eta}$, the smallest budget order at which the oracle rate is attainable.

Interestingly, the minimum sample size per task required for rate optimality can first increase and then decrease as the pretraining budget $mh$ grows. When the budget is small, with $mh<n^{\rho/\eta}$, the optimal risk is
dominated by the error of learning the shared basis, so maintaining rate optimality as $mh$ grows can require larger samples per task to estimate the  basis more accurately. Once the budget is sufficiently large, with
$mh\ge n^{\rho/\eta}$, the optimal risk remains of order $n^{-\rho}$, and further increases in $mh$ allow fewer observations per task without sacrificing rate optimality.

Both regimes are consistent with findings in the meta-learning literature. \citet{meunier2025nonlinear} show that limited within-task sample sizes can restrict the gains from additional tasks
in nonlinear meta-learning. In linear transfer learning, the bound of \citet{niu2024learning} implies that, once the pretraining budget is sufficiently large, the oracle rate can be
attained with a per-task sample size that decreases inversely with the total budget, up to logarithmic factors.

More general minimax risk bounds are established in Appendix~A.8 to quantify the statistical
cost of suboptimal allocations. Specifically, for arbitrary $m,h,n\ge1$,
\begin{equation}\label{eq:comparable-risk}
 \mathfrak B_{m,h,n}  \lesssim n^{-\rho}+(n+N_{\rm eff})^{-\eta} \log^\delta\{e(n+N_{\rm eff})\},
\end{equation}
where $N_{\rm eff}\le mh$ is the effective pretraining sample size defined in (A.17).
This bound is sharp whenever Theorem~\ref{thm:allocation} establishes necessity and also for bounded $m$ and arbitrary $h$ if $d_{\max}\ge2$, as shown in Appendix~A.8. 

Therefore, different allocations of the same pretraining budget can yield different minimax rates.  As an example, consider classification with $d_{\max}=2$, $\alpha=\beta=1$ and $\kappa=2$, so that $\rho=1/2$ and $\eta=2/5$. With a fixed pretraining budget of $mh=n^2$, Theorem~\ref{thm:allocation} implies that $h\asymp n^{1/4}$
suffices to attain the oracle rate $n^{-1/2}$. Under the same budget, a single source task $m=1$ yields the minimax rate $n^{-2/5}$, whereas allocating two observations per task $h=2$ improves the rate to $n^{-4/9}$.

\begingroup
\setlength{\bibsep}{5pt plus 1pt minus 1pt}
\small
\bibliographystyle{abbrvnat}
\bibliography{ref}
\endgroup

\end{document}